\PassOptionsToPackage{table}{xcolor}
\PassOptionsToPackage{capitalise}{cleveref}
\RequirePackage{amsmath}
\RequirePackage{amsfonts}

\documentclass{fairmeta}
\usepackage{newpxtext,newpxmath}
\usepackage{pifont}
\providecommand{\checkmark}{}
\renewcommand{\checkmark}{\ding{52}}
\providecommand{\xmark}{\ding{55}}
\usepackage{tikz}
\DeclareRobustCommand{\pmark}{%
  \tikz[baseline=-0.55ex]{%
    \draw[line width=0.5pt] (0,0) circle (0.65ex);
    \fill (0,0.65ex) arc (90:270:0.65ex) -- cycle;
  }%
}
\usepackage{enumitem}
\usepackage{tabularx}
\usepackage{array}
\usepackage{xurl}
\definecolor{clmblue}{HTML}{C2185B}
\newcommand{\clmhl}[1]{\textcolor{clmblue}{\textbf{#1}}}
\colorlet{metablue}{clmblue}
\colorlet{HeaderBg}{metabg}
\colorlet{RowShade}{metabg!45!white}

\renewcommand{\title}[1]{\newcommand{\titlelist}{{\fontsize{18.5}{22.5}\selectfont\sffamily\bfseries\color{clmblue} #1}}}
\newcommand{\cid}[1]{\texttt{\small\nolinkurl{#1}}}

\newcommand{\TotalTasks}{115}
\newcommand{\TotalTrajectories}{1,150}

\newcommand{\SolvedUnion}{115}
\newcommand{\RefGeomean}{4.52$\times$}

\newcommand{\RefNormScore}{8.9}
\newcommand{\RefHOneOO}{0.048$\times$}
\newcommand{\AstraPass}{108}
\newcommand{\AstraPassPct}{93.9\%}
\newcommand{\AstraNorm}{91.91}
\newcommand{\AstraNormOne}{91.9}
\newcommand{\AstraRelSpd}{97.9\%}

\newcommand{\AstraHOneOO}{1.154$\times$}
\newcommand{\AstraHOneOOLFive}{2.050$\times$}

\newcommand{\AstraCostTotalInt}{\$2,639}
\newcommand{\AstraAnytimeGain}{3.19$\times$}
\newcommand{\NeonPass}{112}
\newcommand{\NeonPassPct}{97.4\%}
\newcommand{\NeonNorm}{72.09}
\newcommand{\NeonNormOne}{72.1}
\newcommand{\NeonRelSpd}{74.0\%}

\newcommand{\NeonHOneOO}{0.828$\times$}
\newcommand{\NeonHOneOOLFive}{1.466$\times$}

\newcommand{\NeonCostTotalInt}{\$1,463}
\newcommand{\NeonAnytimeGain}{2.41$\times$}
\newcommand{\HeliumPass}{105}

\newcommand{\HeliumNorm}{60.09}
\newcommand{\HeliumNormOne}{60.1}
\newcommand{\HeliumRelSpd}{65.8\%}

\newcommand{\HeliumHOneOO}{0.714$\times$}
\newcommand{\HeliumHOneOOLFive}{1.351$\times$}

\newcommand{\HeliumCostTotalInt}{\$833}
\newcommand{\HeliumAnytimeGain}{3.18$\times$}
\newcommand{\SolPass}{107}

\newcommand{\SolNorm}{54.85}
\newcommand{\SolNormOne}{54.9}
\newcommand{\SolRelSpd}{59.0\%}

\newcommand{\SolHOneOO}{0.525$\times$}
\newcommand{\SolHOneOOLFive}{0.843$\times$}

\newcommand{\SolCostTotalInt}{\$624}
\newcommand{\SolAnytimeGain}{4.05$\times$}

\newcommand{\DsNorm}{17.76}
\newcommand{\DsNormOne}{17.8}

\newcommand{\DsCostTotalInt}{\$41}

\newcommand{\KproNorm}{13.70}
\newcommand{\KproNormOne}{13.7}
\newcommand{\KproRelSpd}{21.9\%}

\newcommand{\KproCostTotalInt}{\$441}

\newcommand{\KflashNorm}{13.75}
\newcommand{\KflashNormOne}{13.8}

\newcommand{\KflashCostTotalInt}{\$34}

\newcommand{\QwenNorm}{6.64}
\newcommand{\QwenNormOne}{6.6}

\newcommand{\QwenCostTotalInt}{\$207}

\newcommand{\GlmNorm}{2.77}
\newcommand{\GlmNormOne}{2.8}

\newcommand{\GlmCostTotalInt}{\$298}

\newcommand{\MmNorm}{2.09}
\newcommand{\MmNormOne}{2.1}

\newcommand{\MmCostTotalInt}{\$106}

\newcommand{\AstraVsNeonBoth}{105}
\newcommand{\AstraVsNeonWins}{89}
\newcommand{\NeonVsAstraWins}{13}
\newcommand{\AstraVsNeonTies}{3}
\newcommand{\AstraVsNeonRatio}{1.41$\times$}
\newcommand{\AstraVsNeonCiLo}{1.31$\times$}
\newcommand{\AstraVsNeonCiHi}{1.52$\times$}
\newcommand{\AstraVsNeonRepoLo}{1.30$\times$}
\newcommand{\AstraVsNeonRepoHi}{1.58$\times$}
\newcommand{\AstraCubeXcore}{35/108}
\newcommand{\NeonCubeXcore}{36/112}
\newcommand{\AstraLFiveIpc}{13/14}
\newcommand{\NeonLFiveIpc}{12/15}

\title{C2A-Kernel-Bench: Benchmarking Continuous Kernel Evolution for CUDA-to-Ascend Migration}

\author[1]{Xianpan~Zhou}
\author[2]{Yin~Zhang}
\author[1]{Tao~Wu}

\affiliation[1]{Zhejiang University}
\affiliation[2]{University of Chinese Academy of Sciences}

\date{December 27, 2026}
\correspondence{Xianpan Zhou at \email{zhouxianpan@vip.qq.com}}
\metadata[Project Page]{\url{https://tinytigerpan.github.io/c2a-kernel-bench-web}}

\abstract{%
Cross-architecture kernel migration requires both functional correctness and high performance. Adapting to architectural differences often involves repeated profiling, optimization, and validation on target hardware, a feedback-driven process we call Continuous Kernel Evolution. Autonomous coding agents offer a promising path to automating it. Continually refining optimization strategies from hardware feedback under time constraints is a hallmark of intelligence in coding agents, and with objectively measurable migration time, correctness, and speed, continuous kernel evolution provides a natural testbed for assessing this capability. Migrating kernels from NVIDIA GPUs to Huawei's Ascend~910B3 NPUs exemplifies this challenge: moving from NVIDIA's unified SIMT execution model to the Da~Vinci architecture's decoupled matrix and vector pipelines, explicit on-chip memory management, and cross-pipeline synchronization requires deep algorithmic re-engineering rather than syntactic translation. To evaluate agents in this setting, we introduce \mbox{\clmhl{C2A-Kernel-Bench}}, a benchmark of \TotalTasks{} real-world tasks in which agents start from upstream CUDA or Triton source code, migrating and optimizing kernels on one or multiple Ascend~910B3 NPUs under a fixed wall-clock budget. Evaluating ten frontier models, we find that the four highest-scoring agents reach a first passing implementation in a median of just 10--23\% of the budget, and subsequently achieve \NeonAnytimeGain{}--\SolAnytimeGain{} geometric-mean speedups over that initial implementation on the tasks they ultimately pass. Yet even among these leading agents with similarly high pass rates (91--97\%), final kernel performance varies widely. These findings show that functional correctness is only the starting point: truly capable migration agents must sustain feedback-driven, hardware-aware optimization throughout the remaining budget.\looseness=-1\par
}

\begin{document}

\maketitle

\vspace{-0.25cm}
\begin{figure}[h!]
  \centering
  \includegraphics[width=0.98\textwidth]{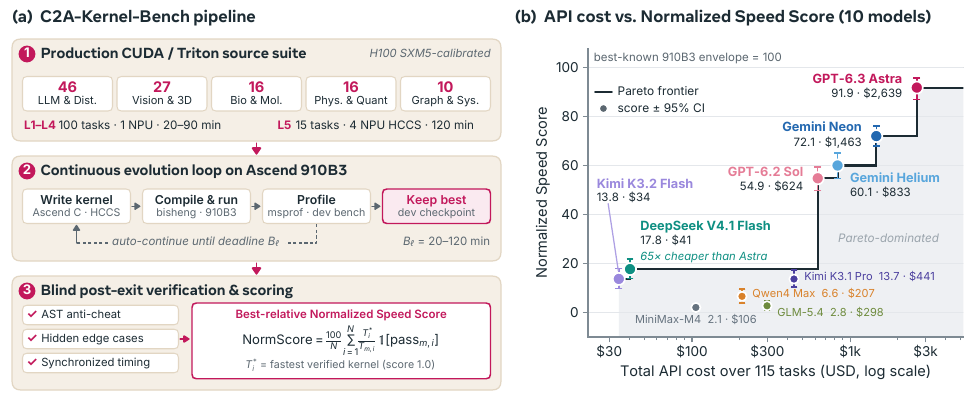}
  \vspace{-0.1cm}
  \caption{\textbf{Overview of C2A-Kernel-Bench and the cost--performance frontier of ten models (115 tasks each).} \textbf{(a)}~Agents migrate production CUDA/Triton operators from five domains to physical Ascend~910B3 NPUs and keep evolving them until a fixed wall-clock deadline (L1--L4: one NPU; L5: four HCCS-connected NPUs). The best verified kernel is checkpointed during the run, verified blindly after the agent exits, and scored with the best-relative Normalized Speed Score. \textbf{(b)}~Total API cost across all 115 tasks (log scale) versus Normalized Speed Score, with 95\% bootstrap CIs. The staircase is the Pareto frontier formed by Kimi K3.2 Flash, DeepSeek V4.1 Flash, GPT-6.2 Sol, Gemini Helium, Gemini Neon, and GPT-6.3 Astra; points in the shaded region are dominated.}
  \label{fig:hero}
\end{figure}

\section{Introduction}
\label{sec:intro}

As AI accelerators diversify, porting compute kernels across architectures has become a central bottleneck in systems development. Across LLM serving, 3D vision, scientific computing, and graph analytics, state-of-the-art operators are typically written first in CUDA or GPU-oriented Triton~\citep{tillet2019triton,kwon2023vllm,dao2024flashattention2,ye2025gsplat}. Migrating them to Huawei's Ascend~910B3 neural processing unit (NPU)---built on the Da~Vinci architecture~\citep{liao2019davinci,huawei2025cann}---requires algorithmic re-engineering rather than syntactic translation. Whereas NVIDIA GPUs expose a unified SIMT hierarchy in which warp shuffles, shared memory, and Tensor Cores share one instruction stream, the 910B3 separates AI Cube (AIC) matrix cores from AI Vector (AIV) SIMD engines with distinct local memory paths, 32-byte alignment, and explicit cross-pipeline synchronization, while multi-NPU nodes connect via full-mesh HCCS links.

Because of these architectural differences, cross-architecture migration demands both functional correctness and sustained hardware-specific optimization. Our correctness-first Ascend~C references for all \TotalTasks{} operators pass every verification check, yet without tuning run only 4.8\% as fast as the upstream kernels on NVIDIA H100~SXM5 GPUs (geometric mean of per-task speed ratios; Appendix~\ref{app:validation}). Closing this gap requires an iterative, feedback-driven loop on target hardware: engineers profile the kernel to expose bottlenecks, revise tiling, on-chip buffering, or synchronization, and re-measure to guide the next revision. We call this sustained compile--profile--rewrite process \emph{continuous kernel evolution}.

Autonomous coding agents offer a promising path to automating continuous kernel evolution. Combining code understanding, reasoning, and tool use, agents can profile kernels on real hardware, diagnose bottlenecks, and iteratively rewrite and verify implementations~\citep{novikov2025alphaevolve,pan2026cannbot}. Faced with a large space of candidate optimizations, an agent must continuously decide which hypotheses to pursue, how aggressively to refactor, and when to change course given empirical feedback and the remaining time. We argue that \textbf{the ability to continually refine decisions in response to feedback while solving complex engineering problems under time constraints is a hallmark of intelligence in coding agents.} Cross-architecture kernel migration provides a demanding, objectively measurable testbed for this capability: an agent must reach a faithful, correct port quickly enough to leave ample time to push the kernel toward hardware limits.

Evaluating this capability requires a benchmark that places initial migration and subsequent optimization under a single wall-clock budget, reflecting how the two phases trade off in practice: the sooner an agent reaches a correct kernel, the more time remains to optimize it, and how effectively it uses that remaining time is an equally decisive test. Most existing benchmarks, however, start from high-level operator specifications~\citep{ouyang2025kernelbench,li2025tritonbench,lange2025robustkbench,saroufim2025backendbench,xing2026flashinferbench,wen2026multikernelbench,cao2026ascendkernelgen,gao2026cannbench} or existing Ascend kernels~\citep{zhang2026ascendgym,huang2026ascendarena} rather than production GPU source code, omitting the time spent understanding and adapting upstream kernels (\cref{tab:related_compare}). Furthermore, one-shot evaluation ($\text{Pass@}k$) offers little incentive to keep optimizing once a kernel passes, while capping the number of evaluations~\citep{zhang2026ascendgym} obscures differences in reasoning, compilation, and debugging efficiency. Existing single-device suites also miss the collective--compute overlap critical to distributed serving and under-represent scientific, 3D, and irregular workloads lacking fused vendor primitives. This leaves a central question unanswered: \emph{Given the same production GPU source code and the same wall-clock budget, how quickly can different agents achieve a correct port, and how far can they push its performance through continuous evolution?}

To answer this question, we introduce \clmhl{C2A-Kernel-Bench}, a containerized benchmark built on Harbor~\citep{merrill2026terminalbench} that evaluates continuous CUDA-to-Ascend kernel evolution on physical Ascend~910B3 NPUs (\cref{fig:hero}a). For each task, an agent receives the upstream CUDA or Triton source code of a real-world operator and a fixed wall-clock budget of 20--120 minutes on one or four NPUs. A continuation protocol keeps the agent optimizing until the deadline, while a development harness tracks the full trajectory and checkpoints every verified speedup improvement. After the run, the best candidate undergoes blind verification with anti-cheat checks and hidden edge cases, and is scored both by a best-relative Normalized Speed Score and against matched upstream latencies measured on NVIDIA H100~SXM5 GPUs.

Across \TotalTrajectories{} trajectories from ten frontier models, our results show that what separates strong agents is not merely reaching correctness, but how early they reach it and how effectively they convert the remaining budget into speed. The four leading agents produce a first passing kernel after a median of 10--23\% of the budget, compared with 33--85\% for the other six, and then achieve geometric-mean speedups of \NeonAnytimeGain{} to \SolAnytimeGain{} from their first valid kernel to their best kernel on verified passing tasks (\cref{sec:evolution}). The top-scoring agent, GPT-6.3 Astra, solves \AstraPass{} of \TotalTasks{} tasks, reaches an aggregate speed ratio of \AstraHOneOO{} against the matched H100~SXM5 baselines, and outperforms the H100 on 55 tasks (\cref{sec:leaderboard}).

Our contributions are as follows.
\begin{itemize}[leftmargin=1.5em,itemsep=2pt,topsep=2pt]
  \item A suite of 115 CUDA/Triton-to-Ascend migration tasks drawn from 65 open-source projects in five disjoint domains, organized into a single-NPU track of increasing complexity (L1--L4, 100 tasks) and a four-NPU HCCS track (L5, 15 tasks), with 576 benchmark shapes, hidden edge cases for 111 tasks, and matched H100 SXM5 baselines (\cref{sec:benchmark}).
  \item An evaluation protocol for continuous evolution under wall-clock budgets, with automatic continuation, best-checkpoint protection, blind verification with transitive-import AST anti-cheat checks, and a best-relative Normalized Speed Score that factors into $\text{Pass@1}\times\bar{s}_{\text{pass}}$ and does not depend on the scale of the Eager baseline (\cref{sec:protocol,sec:metrics}).
  \item \looseness=-1 An evaluation of ten frontier models on all 115 tasks (1,150 trajectories), showing that how agents use the budget after the first correct kernel, rather than whether they reach one, is what separates them (\cref{sec:results}).
  \item An analysis of what distinguishes strong agents: the pace of their optimization loop, their use of Da~Vinci features such as joint Cube+CrossCore synchronization and HCCS IPC, and the robustness of their kernels to hidden edge cases (\cref{sec:analysis}).
\end{itemize}

\section{Related Work}
\label{sec:related}

\paragraph{GPU kernel generation benchmarks.}
KernelBench~\citep{ouyang2025kernelbench} introduced the evaluation of LLMs on 250 PyTorch operators with the \texttt{fast\_p} metric. TritonBench~\citep{li2025tritonbench} covers Triton kernels collected from GitHub and kernels aligned with PyTorch operators; Robust-kbench~\citep{lange2025robustkbench} hardens verification against exploitable benchmark loopholes; BackendBench~\citep{saroufim2025backendbench} tests replacements for PyTorch backend operators on OpInfo edge cases; and FlashInfer-Bench~\citep{xing2026flashinferbench} embeds generated kernels in LLM serving traces. All of them target NVIDIA GPUs and start from PyTorch or serving specifications; none involves migration across vendors.

\paragraph{Ascend NPU benchmarks.}
MultiKernelBench~\citep{wen2026multikernelbench} extends PyTorch-based kernel synthesis to CUDA, Ascend~C, and TPU Pallas. NPUKernelBench~\citep{cao2026ascendkernelgen} evaluates Ascend~C synthesis on 158 tasks, and AscendCraft~\citep{wen2026ascendcraft} studies DSL-guided transcompilation for NPUs. CANN~Bench~\citep{gao2026cannbench} benchmarks 53 operators against an analytically derived hardware-performance limit, CANNBot-CAKE~\citep{pan2026cannbot} studies collaborative agentic kernel evolution, AscendGYM~\citep{zhang2026ascendgym} optimizes 48 Ascend starter kernels under a limit on the number of evaluations, and AscendArena~\citep{huang2026ascendarena} targets repository-level tuning of vendor kernels.

\paragraph{Code translation and iterative optimization.}
Learned code translation~\citep{roziere2020transcoder} and repository-level agent benchmarks~\citep{jimenez2024swebench} evaluate whether a program can be produced that passes tests, not how fast it runs on a new architecture. Iterative refinement with execution feedback~\citep{chen2024selfdebug} and evolutionary coding agents~\citep{novikov2025alphaevolve} show that repeated measure-and-revise loops can steadily improve programs. C2A-Kernel-Bench brings these two threads together: it starts from real CUDA/Triton source, as a translation task does, and measures how far an agent can push the translated kernel within a fixed amount of wall-clock time. As \cref{tab:related_compare} shows, it differs from existing kernel suites in combining production sources, five application domains, four-NPU collective tasks, matched H100 SXM5 baselines, wall-clock budgets with continuation, and best-relative scoring.

\begin{table}[!t]
\centering
\caption{\textbf{Comparison of C2A-Kernel-Bench with representative GPU and Ascend kernel benchmarks.} ``Multi-Dev.'' indicates tasks whose kernels run across several devices with collective communication. ``Hidden + AC'' denotes a held-out test split combined with explicit anti-cheat or anti-reward-hacking enforcement (\checkmark: both; \pmark: one of the two; \xmark: neither).}
\label{tab:related_compare}
\scriptsize
\resizebox{\textwidth}{!}{%
\setlength{\tabcolsep}{4.0pt}
\begin{tabular}{@{}l l l c c c c l@{}}
\toprule
\textbf{Benchmark} & \textbf{Input Spec} & \textbf{Scale} & \textbf{Target HW} & \textbf{Multi-Dev.} & \textbf{Budget Type} & \textbf{Hidden + AC} & \textbf{Headline Metric} \\
\midrule
KernelBench~\citep{ouyang2025kernelbench} & PyTorch & 250 tasks & NVIDIA GPU & \xmark & One-shot / $k$ & \xmark & \texttt{fast\_p} \\
TritonBench~\citep{li2025tritonbench} & NL / PyTorch & 184+166 ops & NVIDIA GPU & \xmark & Zero-/one-shot & \xmark & Exec.\ acc.\ / Speedup \\
Robust-kbench~\citep{lange2025robustkbench} & PyTorch & 200+9 ops & NVIDIA GPU & \xmark & Evolutionary & \pmark & Speedup vs.\ torch \\
FlashInfer-Bench~\citep{xing2026flashinferbench} & Specification & 41 defs / 1.6k workloads & NVIDIA GPU & \xmark & Agent loop & \checkmark & \texttt{fast\_p} (AUC) \\
MultiKernelBench~\citep{wen2026multikernelbench} & PyTorch & 300 tasks & GPU/NPU/TPU & \xmark & One-shot / $k$ & \pmark & Pass@$k$ / SpeedUp$_\alpha$@$k$ \\
NPUKernelBench~\citep{cao2026ascendkernelgen} & API doc + template & 158 tasks & Ascend NPU & \xmark & Zero-shot, Pass@$k$ & \xmark & Pass / Speedup \\
CANN~Bench~\citep{gao2026cannbench} & Specification & 53 ops & Ascend NPU & \xmark & One submission & \checkmark & Weighted score \\
AscendGYM~\citep{zhang2026ascendgym} & Ascend starter & 48 tasks & Ascend NPU & \xmark & $\le$80 evals & \xmark & Speedup / STS \\
\midrule
\rowcolor{HeaderBg}
\textbf{C2A-Kernel-Bench (Ours)} & \textbf{CUDA/Triton src} & \textbf{115 tasks} & \textbf{Ascend NPU} & \textbf{\checkmark{}} & \textbf{Wall-clock} & \textbf{\checkmark{}} & \textbf{NormScore / Cost / $R_{\text{H100}}$} \\
\bottomrule
\end{tabular}}
\end{table}

\section{Method}
\label{sec:benchmark}

\subsection{Task Formulation}
\label{sec:formulation}

Each task asks an agent to reimplement one GPU operator as a native Ascend~C kernel and to make it as fast as possible within a wall-clock budget $B_\ell$. Inside its workspace the agent finds the upstream CUDA/Triton source, a precise mathematical specification with dtypes, tolerances, and edge-case requirements, a PyTorch Eager reference, the measured H100 SXM5 latencies, and an Ascend~C starter scaffold (build scripts, an operator prototype, a Python binding, and an entry point \texttt{solution.py}). It must deliver a \texttt{solution.py} whose hot path calls a compiled Ascend~C extension. We evaluate the best verified kernel the agent produces at any time during the run, so a task rewards both reaching a correct kernel and continuing to improve it afterwards.

\subsection{Task Construction}
\label{sec:construction}

\paragraph{Sources and selection.}
The tasks come from 65 production open-source CUDA/Triton projects in deep learning, graphics, and scientific computing. The most frequent sources are vLLM (26 tasks), FlashInfer (8), gsplat (5), PyTorch (4), OpenFold (4), NVIDIA CUDA Samples (3), and OpenMM (3); the remaining projects cover scientific computing, genomics, physical simulation, graph analytics, and retrieval. Operators were selected by three criteria: (i)~the reference must be a real upstream CUDA/Triton production kernel, whose source file ships with the task; (ii)~trivial elementwise operators are excluded in favor of kernels that require memory-access fusion, irregular access or scattered writes, Cube--Vector cooperation, low-bit dequantization, or fusion of multi-device communication with computation; and (iii)~the kernel must admit a fair latency comparison between H100 SXM5 and Ascend~910B3. We also excluded operators for which \texttt{torch\_npu} already provides a native fused implementation. 

\paragraph{Specification, tests, and baselines.}
Each task defines five or six benchmark shapes (576 in total) that reflect realistic workloads, dtype-dependent tolerances, and hidden boundary cases that are never shown to the agent. The H100 SXM5 baseline of every shape is measured on the upstream kernel, on one H100 SXM5 for L1--L4 and on four NVLink-connected H100 SXM5 GPUs for L5. Each task also ships a correctness-first Ascend~C oracle solution, which shows that the task is solvable and exercises the build and anti-cheat paths but is not tuned for speed. Appendix~\ref{app:construction} gives the tolerance schedule, the baseline measurement procedure, and the oracle details.

\paragraph{Domains and tiers.}
Each task is indexed by an application domain and by a tier (\cref{tab:taxonomy} in Appendix~\ref{app:construction}). The five domains are disjoint: \emph{LLM \& distributed systems} (46 tasks), \emph{vision, 3D \& multimodal} (27), \emph{bio, genomics \& molecular science} (16), \emph{physics, PDE, signal \& quant} (16), and \emph{graph, retrieval \& irregular systems} (10). Tiers form a single-NPU ladder of increasing complexity and budget---L1 (10 tasks, 20~min), L2 (10, 30~min), L3 (25, 45~min), and L4 (55, 90~min)---and an orthogonal multi-NPU tier, L5 (15 tasks, 120~min), which runs on four Ascend~910B3 NPUs in one server connected by full-mesh HCCS and fuses HCCL collectives with computation. Appendix~\ref{app:construction} lists the operators of every domain and tier.

\subsection{Continuous Evolution Protocol}
\label{sec:protocol}

Each trial runs an autonomous coding agent in a Docker container with dedicated physical NPUs (one for L1--L4, four for L5) and a hard wall-clock deadline $B_\ell$. The hidden tests, verification scripts, and evaluation baselines are not mounted in the container while the agent runs. Three mechanisms turn the run into a continuous optimization process rather than a single attempt.

\paragraph{Development harness and checkpointing.}
After each edit and build, the agent runs a visible harness (\texttt{dev\_bench.py}) that checks correctness on the benchmark shapes, reports speedup and hardware utilization, prints the elapsed and remaining time, and appends the result to an optimization trace. Whenever the harness records a new best verified speedup, it saves the workspace, including the compiled extension, as the best checkpoint. The agent can restore this checkpoint at any time, so an experiment that breaks correctness or slows the kernel down costs only time. Agents can also profile with \texttt{msprof}.

\paragraph{Automatic continuation.}
The instructions tell the agent not to stop after the first passing kernel and to use the whole budget. If the agent nevertheless ends its turn before the soft deadline, the harness starts a new turn that reports the remaining time and the current best result and asks the agent to form and test a new optimization hypothesis. A trial ends when a turn finishes after the soft deadline or when the hard deadline is reached; in the latter case the harness kills the agent and proceeds to verification. The soft deadline is $B_\ell$ minus a margin reserved for final verification. Appendix~\ref{app:measure} gives the margins and the turn cap.

\paragraph{Blind verification.}
When the run ends, the harness backs up the workspace, mounts the read-only hidden test suite (\texttt{/tests}), evaluates the final workspace and, if it differs, the best checkpoint, and keeps the candidate with the higher verified score. A hard timeout therefore never discards the best kernel found earlier in the run. A submission must pass three checks. (i)~\emph{Anti-cheat}: the verifier computes the closure of local modules imported from \texttt{solution.py}, requires a compiled Ascend extension (\texttt{.so}) on the hot path, and rejects banned high-level operators in any reachable file. (ii)~\emph{Correctness}: outputs must match the reference on all benchmark shapes and hidden edge cases. (iii)~\emph{Timing}: we measure device-synchronized Ascend~910B3 latency after warm-up ($T_{m,i}$, the geometric mean over benchmark shapes), together with the latency of the PyTorch Eager reference in the same process, on the same NPU, and with the same inputs, and compute an analytical hardware-attained percentage ($\text{HAP}\in[0,100\%]$) from a roofline model~\citep{williams2009roofline}. Appendix~\ref{app:measure} specifies the three checks.

\subsection{Metrics}
\label{sec:metrics}

Prior kernel benchmarks usually report either the speedup over PyTorch Eager averaged over passing tasks or the thresholded \texttt{fast\_p}. The former is biased when pass rates differ and is dominated by the large variation in Eager overhead across tasks; the latter ignores improvements that do not cross the threshold. We instead use a best-relative Normalized Speed Score over all $N{=}115$ tasks. For task $i$, let $\mathcal{P}_i$ be the set of models with a verified passing kernel and let $T_i^* = \min_{m' \in \mathcal{P}_i} T_{m',i}$ be the fastest verified Ascend~910B3 latency. The per-task score of model $m$ and its aggregate are
\begin{equation}
  s_{m,i} = \begin{cases}
    T_i^* / T_{m,i} \in (0, 1], & \text{if } m \in \mathcal{P}_i,\\
    0, & \text{otherwise,}
  \end{cases}
  \qquad
  \mathrm{NormScore}(m) = \frac{100}{N}\sum_{i=1}^{N} s_{m,i} \in [0, 100].
  \label{eq:normscore}
\end{equation}
Every task is solved by at least one evaluated model, and no correctness-first reference is faster than $T_i^*$; we release the per-task latencies $T_i^*$ alongside the benchmark for reproducible comparison. This score has two key properties.
Each task contributes at most $100/N$ points, however slow its Eager reference is, and the score factors exactly as $\mathrm{NormScore}(m) = \mathrm{Pass@1}(m)\times\bar{s}_{\text{pass}}(m)$, which separates functional coverage from the relative speed of passing kernels, $\bar{s}_{\text{pass}}(m) = \frac{1}{|\mathcal{P}_m|}\sum_{i\in\mathcal{P}_m} s_{m,i}$, where $\mathcal{P}_m$ is the set of tasks that $m$ passes. We also report Pass@1, the speedup over Eager on passing tasks, mean HAP, and the cross-hardware speed ratio $R_{\text{H100}} = \mathrm{geomean}_{i \in \mathcal{P}_m}(T_{\text{H100-SXM5},i} / T_{m,i})$, for which values above $1\times$ mean that the Ascend kernel is faster than the H100 baseline.

\section{Experimental Setup}
\label{sec:setup}

We evaluate ten frontier models: GPT-6.3 Astra and GPT-6.2 Sol, Gemini Neon and Gemini Helium, DeepSeek V4.1 Flash, Kimi K3.1 Pro and Kimi K3.2 Flash, Qwen4 Max, GLM-5.4, and MiniMax-M4. Each model runs in an agentic coding harness that it supports: the GPT models in Codex CLI (0.177.3), the Gemini models in Antigravity CLI (1.5.30), and the other six models in Claude Code (2.1.347) through compatible API endpoints. All models use the same \texttt{\textit{xhigh}} reasoning effort setting, the same container image and instructions, and the same budgets, continuation protocol, and verification. The image is based on vllm-ascend v0.11.0rc0 with CANN 8.2.RC1, PyTorch 2.7.1, and \texttt{torch\_npu} 2.7.1; containers have network access, which the agent CLIs need to reach the model APIs.

Each model is evaluated once per task, yielding \TotalTrajectories{} trajectories in total. Trials run on eight-NPU Ascend~910B3 servers (full-mesh HCCS) with dedicated device allocation per trial, and agents consistently utilize their full budgets. We record token usage to report total API cost using published standard rates (Appendix~\ref{app:cost}), and compute 95\% bootstrap confidence intervals over tasks alongside paired significance tests (exact McNemar, binomial, and Wilcoxon signed-rank).

\section{Results}
\label{sec:results}

\subsection{Main Results}
\label{sec:leaderboard}

\begin{figure}[t]
  \centering
  \includegraphics[width=0.95\textwidth]{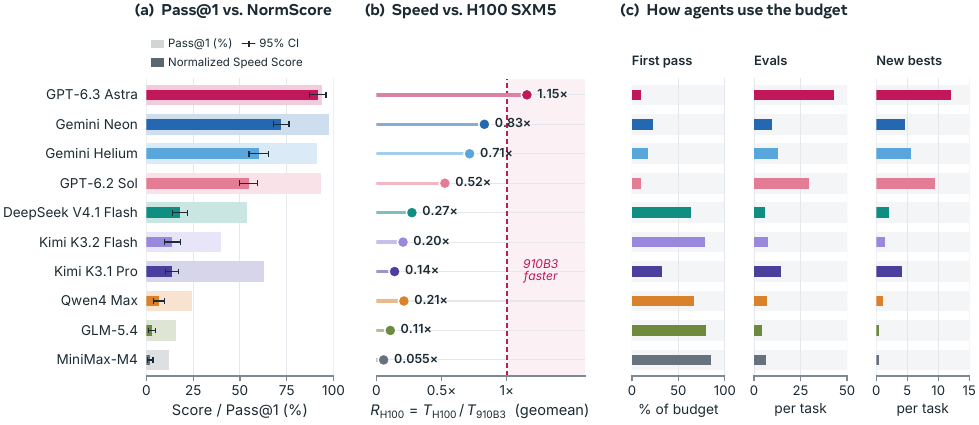}
  \caption{\textbf{Score decomposition, comparison with H100 SXM5, and budget use.} \textbf{(a)}~Pass@1 (light bars) and Normalized Speed Score (dark bars, 95\% bootstrap CIs). Since $\mathrm{NormScore}=\mathrm{Pass@1}\times\bar{s}_{\text{pass}}$, the difference between the two bars reflects how far passing kernels fall short of the fastest known kernels. \textbf{(b)}~Geometric-mean speed ratio $R_{\text{H100}}$ against the matched H100 SXM5 baselines over all passing tasks; values above $1\times$ (shaded) mean that the Ascend~910B3 kernel is faster. \textbf{(c)}~How agents use the budget: median fraction of the budget at which the development harness first records a correct kernel, mean number of development-harness runs per task, and mean number of improvements of the best verified speedup per task. Each measure has its own scale, printed below the column; \cref{tab:evolution} in Appendix~\ref{app:evolution} gives every measure with exact values.}
  \label{fig:score_h100}
\end{figure}

\cref{tab:leaderboard} and \cref{fig:score_h100} summarize the main results.

\begin{table}[!b]
\centering
\caption{\textbf{Main results for ten models on all 115 tasks (1,150 trajectories).} Models are ranked by Normalized Speed Score (\cref{eq:normscore}) with 95\% bootstrap CIs. $\bar{s}_{\text{pass}}$ is the mean relative speed $T_i^*/T_{m,i}$ on passing tasks; ``Spd vs.\ Eager'' is the geometric-mean speedup over PyTorch Eager on passing tasks. $R_{\text{H100}}$ is the geometric-mean speed ratio against the matched H100 SXM5 baselines.}
\label{tab:leaderboard}
\footnotesize
\setlength{\tabcolsep}{3.5pt}
\begin{tabular*}{\textwidth}{@{\extracolsep{\fill}}l c c c c c c r@{}}
\toprule
\textbf{Model} & \textbf{NormScore} & \textbf{Pass@1} & $\bar{s}_{\text{pass}}$ & \textbf{Spd vs.} & \textbf{HAP} & \textbf{$R_{\text{H100}}$} & \textbf{Total Cost} \\
 & \textbf{(0--100, 95\% CI)} & \textbf{(of 115)} & \textbf{(\%)} & \textbf{Eager} & \textbf{(\%)} & & \textbf{(USD)} \\
\midrule
GPT-6.3 Astra & \textbf{91.91} {\scriptsize[87.1, 95.9]} & 93.9\% (108) & \textbf{97.9} & \textbf{103.1$\times$} & \textbf{26.9} & \textbf{1.154$\times$} & \$2,639 \\
Gemini Neon & 72.09 {\scriptsize[68.0, 76.2]} & \textbf{97.4\% (112)} & 74.0 & 73.9$\times$ & 21.6 & 0.828$\times$ & \$1,463 \\
Gemini Helium & 60.09 {\scriptsize[54.8, 65.2]} & 91.3\% (105) & 65.8 & 66.0$\times$ & 18.0 & 0.714$\times$ & \$833 \\
GPT-6.2 Sol & 54.85 {\scriptsize[49.9, 59.5]} & 93.0\% (107) & 59.0 & 46.5$\times$ & 17.4 & 0.525$\times$ & \$624 \\
DeepSeek V4.1 Flash & 17.76 {\scriptsize[13.9, 21.9]} & 53.9\% (62) & 32.9 & 28.9$\times$ & 11.2 & 0.272$\times$ & \$41 \\
Kimi K3.2 Flash & 13.75 {\scriptsize[9.8, 18.1]} & 40.0\% (46) & 34.4 & 21.4$\times$ & 12.8 & 0.204$\times$ & \textbf{\$34} \\
Kimi K3.1 Pro & 13.70 {\scriptsize[10.4, 17.3]} & 62.6\% (72) & 21.9 & 14.9$\times$ & 7.4 & 0.139$\times$ & \$441 \\
Qwen4 Max & 6.64 {\scriptsize[3.9, 9.6]} & 24.3\% (28) & 27.3 & 7.8$\times$ & 9.7 & 0.211$\times$ & \$207 \\
GLM-5.4 & 2.77 {\scriptsize[1.1, 4.7]} & 15.7\% (18) & 17.7 & 5.3$\times$ & 9.0 & 0.106$\times$ & \$298 \\
MiniMax-M4 & 2.09 {\scriptsize[0.8, 3.6]} & 12.2\% (14) & 17.1 & 2.9$\times$ & 4.3 & 0.055$\times$ & \$106 \\
\bottomrule
\end{tabular*}
\end{table}

\paragraph{Coverage versus speed.}
Four models form a clear leading group. Gemini Neon passes the most tasks (\NeonPass{}/115, \NeonPassPct{}), followed by GPT-6.3 Astra (\AstraPass{}/115, \AstraPassPct{}; the difference is not significant, exact McNemar test $p{=}0.34$), GPT-6.2 Sol (\SolPass{}/115), and Gemini Helium (\HeliumPass{}/115). Their Normalized Speed Scores, however, are spread widely: \AstraNorm{} for Astra, \NeonNorm{} for Neon, \HeliumNorm{} for Helium, and \SolNorm{} for Sol. The decomposition in \cref{eq:normscore} explains the spread. On the tasks it solves, Astra's kernels reach on average \AstraRelSpd{} of the best-known speed, Neon \NeonRelSpd{}, Helium \HeliumRelSpd{}, and Sol \SolRelSpd{}. Below this group the scores drop sharply: DeepSeek V4.1 Flash scores \DsNorm{}, Kimi K3.2 Flash \KflashNorm{}, Kimi K3.1 Pro \KproNorm{}, Qwen4 Max \QwenNorm{}, GLM-5.4 \GlmNorm{}, and MiniMax-M4 \MmNorm{}. Every task is solved by at least one model (\SolvedUnion{}/115). Pass@1 alone would understate these differences. Kimi K3.1 Pro passes more tasks than DeepSeek (62.6\% vs.\ 53.9\%) but scores lower, because its passing kernels reach only \KproRelSpd{} of the best-known speed; and DeepSeek passes more than half as many tasks as Astra, yet scores about one fifth as much.

\paragraph{Comparison with H100 SXM5.}
Against the matched H100 SXM5 baselines (\cref{fig:score_h100}b), GPT-6.3 Astra reaches an aggregate $R_{\text{H100}}$ of \AstraHOneOO{} over its 108 passing tasks and is faster than the H100 on 55 of them. Gemini Neon reaches \NeonHOneOO{} (faster on 44 of 112 tasks), Gemini Helium \HeliumHOneOO{} (37 of 105), and GPT-6.2 Sol \SolHOneOO{} (31 of 107). The remaining models stay well below parity (0.055--0.272$\times$), as does the correctness-first reference (\RefHOneOO{}). Matching GPU performance on the 910B3 is therefore possible, but only after substantial optimization beyond a functional port, which is the subject of the next section.

\subsection{Evolution within the Budget}
\label{sec:evolution}

\begin{figure}[t]
  \centering
  \includegraphics[width=0.95\textwidth]{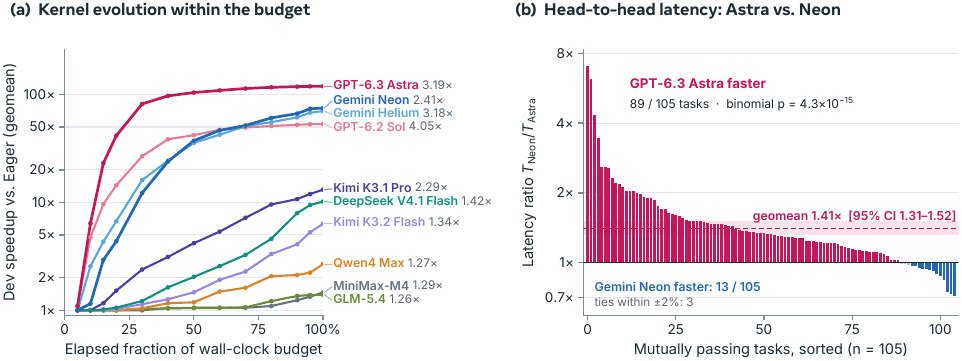}
  \caption{\textbf{Kernel evolution within the budget and head-to-head latency.} \textbf{(a)}~Geometric-mean development speedup over PyTorch Eager within the budget (unsolved tasks count as $1\times$) versus the elapsed fraction of the budget. The number after each model name is its geometric-mean gain from the first valid kernel to the best kernel within the budget, computed over the tasks on which the model's final kernel passes verification. \textbf{(b)}~Ratio of Ascend~910B3 latencies, $T_{\text{Neon}}/T_{\text{Astra}}$, on the \AstraVsNeonBoth{} tasks passed by both models (log scale; bars above $1\times$ favor Astra), with the geometric mean and its 95\% CI. Astra is faster on \AstraVsNeonWins{} tasks and Neon on \NeonVsAstraWins{}, with \AstraVsNeonTies{} ties (geometric mean \AstraVsNeonRatio{}, $p{=}4.3\times 10^{-15}$).}
  \label{fig:anytime_h2h}
\end{figure}

\paragraph{Strong agents reach correctness early and keep improving.}
\cref{fig:score_h100}c and \cref{fig:anytime_h2h}a show how each model spends its budget; \cref{tab:evolution} in Appendix~\ref{app:evolution} lists every measure. The four leading models record their first correct kernel after a median of 10--23\% of the budget (GPT-6.2 Sol 10\%, GPT-6.3 Astra 10\%, Gemini Helium 18\%, Gemini Neon 23\%) and then keep optimizing for the rest of the run. Astra runs the development harness 43.1 times per task on average and improves its best result 12.1 times, which, on the tasks it finally passes, raises its geometric-mean speedup by \AstraAnytimeGain{} from the first correct kernel to the best one. Sol runs 29.8 evaluations per task and gains \SolAnytimeGain{}, Helium gains \HeliumAnytimeGain{}, and Neon \NeonAnytimeGain{}. Sol's large relative gain starts from slower first kernels, so its final speed remains below Astra's. The other six models need 33--85\% of the budget to reach a first correct kernel, improve it about four times per task at most, and gain 1.26--2.29$\times$. For both Astra and Neon, the number of development runs on a task is correlated with the gain (Spearman $\rho{=}0.45$, $p{=}8.0\times 10^{-7}$ for Astra; $\rho{=}0.51$, $p{=}1.0\times 10^{-8}$ for Neon).

\paragraph{Continuation and checkpointing matter.}
Agents often end their turn before the deadline, especially weaker ones: 52--63\% of the trials of DeepSeek, Kimi K3.1 Pro, GLM-5.4, and MiniMax-M4 were continued at least once, compared with 8--29\% for the four leading models. Continuation turns improved the best result in 95 of the 408 continued trials, and in 16 of those the continuation produced the first correct kernel of the run; 10 of these 16 went on to pass blind verification, so without the protocol these gains would have been lost. Checkpointing also matters: the best checkpoint was selected over the final workspace for 22.2\% (24/108) of Astra's, 16.8\% (18/107) of Sol's, 15.2\% (17/112) of Neon's, and 10.5\% (11/105) of Helium's passing submissions, typically because an aggressive late rewrite slowed the kernel down or broke the build (\cref{tab:evolution}, Appendix~\ref{app:evolution}).

\subsection{Breakdown by Track and Domain}
\label{sec:breakdown}

\begin{figure}[t]
  \centering
  \includegraphics[width=0.95\textwidth]{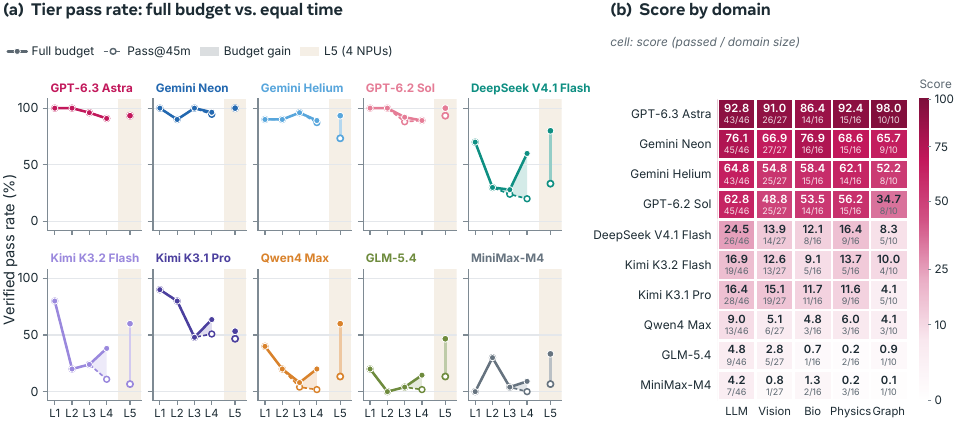}
  \caption{\textbf{Pass rates by tier and scores by domain.} \textbf{(a)}~Pass rate of each model on the single-NPU tiers L1--L4 and on the four-NPU tier L5 (beige). Solid lines with filled markers show Pass@1 with the full budget; dashed lines with hollow markers show Pass@45m ($t{\le}45$~min). The shaded area marks tasks that were passed only after 45~min and accounts for the apparent rise from L3 to L4 for mid-tier models, since the L4 budget is twice that of L3. \textbf{(b)}~Normalized Speed Score by application domain; each cell also gives the number of passed tasks out of the domain size.}
  \label{fig:tier_domain}
\end{figure}

\paragraph{Single-NPU track.}
With full budgets (\cref{fig:tier_domain}a, solid lines), mid-tier models appear to do better on L4 than on L3: DeepSeek rises from 28\% to 60\%, and Qwen4 Max from 8\% to 20\%. The timestamps of first passes show that this is an effect of the budget, since L4 allows 90~min and L3 only 45~min. Kimi K3.1 Pro shows the same pattern (48\% on L3, 64\% on L4). Under a common limit of 45~min (Pass@45m, dashed lines), the pass rate decreases from L1 to L4 for DeepSeek ($70\% \to 30\% \to 24\% \to 20\%$) and Qwen4 Max ($40\% \to 20\% \to 4\% \to 2\%$), and almost does for Kimi K3.1 Pro ($90\% \to 80\% \to 48\% \to 51\%$), while Astra stays high ($100\% \to 100\% \to 96\% \to 91\%$). The extra budget of L4 thus mostly helps slower models reach correctness, which is consistent with \cref{sec:evolution}.

\paragraph{Multi-NPU track.}
L5 tests the depth of optimization more than the ability to produce a working kernel. Functional multi-NPU implementations built on standard HCCL collectives are within reach of most models (53--100\% Pass@1 for eight of the ten), but high scores require custom overlap of communication and computation through HCCS IPC (Astra 92.9, Neon 78.0, Helium 66.3, Sol 53.5, DeepSeek 28.4, and 9.0--22.8 for the others; see Appendix~\ref{app:tiers}). Comparing four HCCS-connected 910B3 NPUs with four NVLink-connected H100 SXM5 GPUs, Astra reaches an $R_{\text{H100}}$ of \AstraHOneOOLFive{} (faster on 10 of 14 passing tasks), Neon \NeonHOneOOLFive{} (8 of 15), Helium \HeliumHOneOOLFive{} (8 of 14), and Sol \SolHOneOOLFive{} (6 of 15). The strongest L5 kernels fuse peer-to-peer HCCS IPC transfers with on-chip computation and thereby avoid the host-side NCCL launch and synchronization overhead of the multi-GPU baselines, so part of this advantage reflects overhead in the baseline implementations rather than raw hardware capability.

\paragraph{Domains.}
\cref{fig:tier_domain}b breaks the score down by domain. GPT-6.3 Astra is consistent across domains (86.4--98.0) and scores highest on graph, retrieval \& irregular systems (98.0, 10/10 passed). The other three leading models all score lowest in that same domain (Neon 65.7, Helium 52.2, Sol 34.7), 32--63 points below Astra. The remaining models do best on LLM \& distributed systems (DeepSeek 24.5, Kimi K3.2 Flash 16.9, Kimi K3.1 Pro 16.4, Qwen4 Max 9.0, GLM-5.4 4.8, MiniMax-M4 4.2), plausibly because attention, RMSNorm, and MoE kernels are well represented in their training data, and score much lower on scientific, molecular, and graph kernels (0.1--16.4).

\subsection{Cost}
\label{sec:cost}

Plotting total 115-task API cost against Normalized Speed Score (\cref{fig:hero}b) yields a frontier of six models. At the low end, Kimi K3.2 Flash (\KflashCostTotalInt{}, score \KflashNormOne{}) and DeepSeek V4.1 Flash (\DsCostTotalInt{}, \DsNormOne{}) complete all 115 tasks for under \$45. DeepSeek dominates Kimi K3.1 Pro (\KproCostTotalInt{}, \KproNormOne{}), Qwen4 Max (\QwenCostTotalInt{}, \QwenNormOne{}), GLM-5.4 (\GlmCostTotalInt{}, \GlmNormOne{}), and MiniMax-M4 (\MmCostTotalInt{}, \MmNormOne{}) on both axes. The frontier then jumps to the leading group: GPT-6.2 Sol (\SolCostTotalInt{}, \SolNormOne{}), Gemini Helium (\HeliumCostTotalInt{}, \HeliumNormOne{}), Gemini Neon (\NeonCostTotalInt{}, \NeonNormOne{}), and GPT-6.3 Astra (\AstraCostTotalInt{}, \AstraNormOne{}). Sol reaches 60\% of Astra's score at 24\% of its total cost, while Astra spends \$1,176 more than Neon across the benchmark for 19.8 more points. Because continuous evolution runs many turns over a long context, 97--99\% of input tokens are prompt-cache hits, and cache reads become the largest billing item for many models (71.7\% of Astra's spend, 70.4\% of Kimi K3.1 Pro's, and 62.9\% of Sol's; Appendix~\ref{app:cost}). The low cache-read prices of DeepSeek and Kimi K3.2 Flash (\$0.006 per million tokens) explain most of their cost advantage.

\section{What Distinguishes Strong Agents}
\label{sec:analysis}

\begin{figure}[t]
  \centering
  \includegraphics[width=0.95\textwidth]{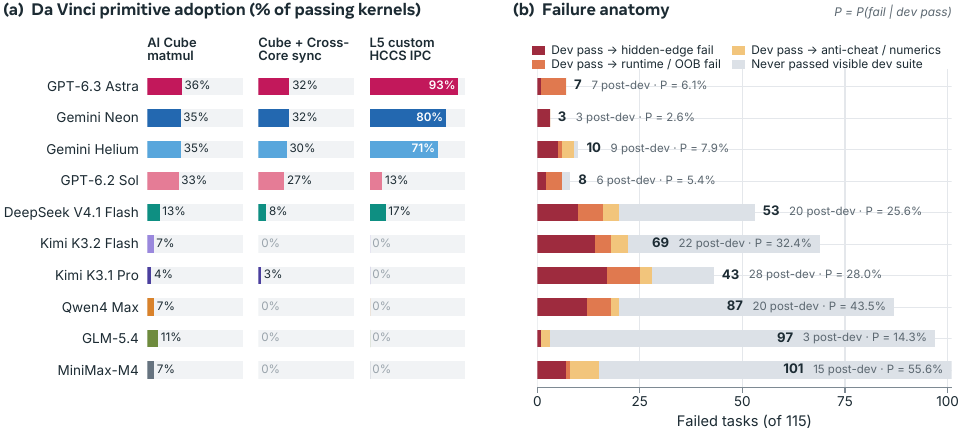}
  \caption{\textbf{Use of Da~Vinci features and failure modes.} \textbf{(a)}~Share of each model's passing kernels that use AI Cube (AIC) matrix units, joint Cube+CrossCore synchronization, and custom HCCS IPC handles (the last as a share of passing L5 tasks), from static analysis of all source files. \textbf{(b)}~Failures that occurred after the visible development tests had passed (hidden boundary cases, runtime or out-of-bounds faults, anti-cheat or numerical errors), and tasks on which the visible tests were never passed. Labels give the number of failures, the number that occurred after a development pass, and $P = P(\text{fail}\mid\text{dev pass})$.}
  \label{fig:microarch_failures}
\end{figure}

\paragraph{Small, measured edits.}
On the \AstraVsNeonBoth{} tasks solved by both GPT-6.3 Astra and Gemini Neon (\cref{fig:anytime_h2h}b), Astra's kernels are \AstraVsNeonRatio{} faster in geometric mean (task-level 95\% CI [\AstraVsNeonCiLo{}, \AstraVsNeonCiHi{}]; repository-clustered 95\% CI [\AstraVsNeonRepoLo{}, \AstraVsNeonRepoHi{}]). Astra is faster on \AstraVsNeonWins{} tasks and Neon on \NeonVsAstraWins{}, with \AstraVsNeonTies{} ties within $\pm 2\%$ (exact binomial test, $p{=}4.3\times 10^{-15}$; Wilcoxon signed-rank test, $p{=}3.9\times 10^{-15}$). Astra also generates 3.56$\times$ fewer output tokens than Neon (100k vs.\ 356k per task) and shorter Ascend~C code (median 546 vs.\ 1,182 lines). Together with its much higher number of development runs (\cref{tab:evolution}), this points to a loop of small, profile-guided edits that are each measured, rather than infrequent rewrites of whole files.

\paragraph{Hardware-specific features.}
Static analysis of all passing multi-file Ascend~C implementations (\cref{fig:microarch_failures}a) shows that the score ranking matches the use of two hardware-specific features. The first is joint use of the AI Cube and cross-core synchronization. Exploiting the decoupled AIC/AIV pipelines of the 910B3 requires combining Cube matrix blocks with explicit cross-core barriers. The four leading models do this regularly (GPT-6.3 Astra \AstraCubeXcore{}, 32.4\%; Gemini Neon \NeonCubeXcore{}, 32.1\%; Gemini Helium 31/105, 29.5\%; GPT-6.2 Sol 29/107, 27.1\%), DeepSeek V4.1 Flash does so in 5 of its 62 passing kernels (8.1\%) and Kimi K3.1 Pro in 2 of 72, and Kimi K3.2 Flash, Qwen4 Max, GLM-5.4, and MiniMax-M4 never do (0 of 106 combined). The second is custom peer-to-peer communication over HCCS on the L5 tasks. Replacing blocking HCCL calls with peer-memory handles underlies the L5 speed ratios of 1.35--2.05$\times$ over 4$\times$H100 SXM5 that the three IPC-using models reach (\cref{sec:breakdown}). Astra uses custom HCCS IPC on \AstraLFiveIpc{} (92.9\%) of its passing L5 tasks, Neon on \NeonLFiveIpc{} (80.0\%), and Helium on 10/14 (71.4\%), compared with 2/15 (13.3\%) for Sol, 2/12 (16.7\%) for DeepSeek, and 0/38 for the other five models together. Sol is the exception that proves the point: it passes all 15 L5 tasks but rarely writes custom IPC, and its L5 speed ratio (\SolHOneOOLFive{}) is the only one of the leading group below parity. These features are rarely needed for a first correct port; they appear during later optimization, which weaker models seldom reach.

\paragraph{Robustness to hidden edge cases.}
\cref{fig:microarch_failures}b classifies every failure by whether the agent ever passed the visible development harness and by the reason the blind verifier rejected the submission. For the four leading models, almost every failure occurred after the visible development tests had passed (7/7 for Astra, 3/3 for Neon, 6/8 for Sol, and 9/10 for Helium). Their conditional failure rates $P(\text{fail}\mid\text{dev pass})$ are low, 2.6--7.9\%, and the failures come mostly from hidden boundary shapes (e.g., unaligned UB tails) and from out-of-bounds faults on extreme shapes. Mid-tier models fail in both ways: on many tasks they never pass the visible tests, and when they do, they often fail the hidden ones ($P(\text{fail}\mid\text{dev pass})$ of 25.6\% for DeepSeek, 28.0\% for Kimi K3.1 Pro, 32.4\% for Kimi K3.2 Flash, 43.5\% for Qwen4 Max, and 55.6\% for MiniMax-M4). Without the hidden boundary cases, these overfitted kernels would have been counted as correct.

\paragraph{Case studies.}
Appendix~\ref{app:cases} follows five trajectories in detail. On \cid{l4-deformable-attn-msda}, for example, Astra ran 51 profile-guided iterations and turned an initial scalar port running at $0.82\times$ Eager into a vectorized kernel with coalesced UB access ($17.8\times$ over Eager), $2.12\times$ faster than Neon's kernel and $3.19\times$ faster than DeepSeek's.

\section{Conclusion}
\label{sec:conclusion}

We presented \clmhl{C2A-Kernel-Bench}, a benchmark that evaluates AI agents on the continuous evolution of production CUDA/Triton kernels into fast Ascend kernels, on real single- and four-NPU hardware, under fixed wall-clock budgets, with matched H100 SXM5 baselines and blind verification. Our evaluation of ten frontier models shows that the best agents already solve 91--97\% of the tasks and often surpass the H100 baselines. What separates models is less whether they reach a correct kernel than what they do afterwards: strong agents reach correctness early, run tight measure-and-revise loops, adopt Ascend-specific features such as Cube+CrossCore synchronization and HCCS IPC, and produce kernels that hold up on hidden edge cases. All 115 containerized Harbor tasks, verifiers, and baselines are available at \url{https://github.com/TinyTigerPan/C2A-Kernel-Bench}.

\bibliographystyle{unsrtnat}
\bibliography{references}

\clearpage
\beginappendix
\renewcommand{\arraystretch}{0.90}

\section{Task Construction Details}
\label{app:construction}

\paragraph{Specification and tests.}
Each task defines five or six benchmark shapes (576 in total) that reflect realistic workloads, and 111 of the 115 tasks add hidden boundary cases that are never shown to the agent, such as tails not aligned to 32 bytes, prime dimensions, empty or single-row batches, and extreme logits or masks. Tolerances depend on the data type and on how errors accumulate: typically $10^{-4}$ (up to $10^{-3}$) absolute and relative error for FP32 vector and scientific kernels, $2\times10^{-2}$ to $3.5\times10^{-2}$ for FP16/BF16 fused, matmul, and attention kernels (up to $5\times10^{-2}$ for long low-bit accumulation chains), and exact matching with deterministic tie-breaking for index, sorting, routing, and bitwise outputs.

\paragraph{H100 SXM5 baselines.}
The H100 SXM5 baseline for each shape is measured by running the upstream CUDA kernel natively on an H100 SXM5 (80GB HBM3, 700W) and timing it with CUDA events; kernels shorter than 80~$\mu$s are timed inside CUDA graphs to remove launch overhead. The 15 L5 tasks are calibrated on four NVLink-connected H100 SXM5 GPUs using NCCL.

\paragraph{Oracle solutions.}
Each task has a correctness-first Ascend~C oracle solution that passes its benchmark shapes and hidden cases on hardware. The oracle only demonstrates that the task is solvable and that the build and anti-cheat paths work; it is not tuned for speed and on some complex Cube or 3D tasks is slower than Eager.

\paragraph{Domains.}
Each task is indexed by application domain and by tier (\cref{tab:taxonomy}). The five domains are disjoint:
(i)~\emph{LLM \& distributed systems} (46 tasks: fused RMSNorm and quantization, MoE routing and grouped GEMM, MLA~\citep{deepseek2024v2,deepseek2024v3}, GQA and sparse attention, Mamba-2~\citep{dao2024mamba2} and linear recurrences, BitNet~1.58b LUT GEMM, constrained decoding, and TP4/EP4/SP4/DP4 collectives);
(ii)~\emph{vision, 3D \& multimodal} (27 tasks: 2D/3D Gaussian splatting~\citep{ye2025gsplat}, NATTEN, RAFT~\citep{teed2020raft} 4D correlation, FlexAttention and video sparse attention, NeRFAcc ray marching, \texttt{nvdiffrast}, deformable attention, 3D sparse convolution, SGM stereo dynamic programming, Instant-NGP hash grids, and DiT AdaLN);
(iii)~\emph{bio, genomics \& molecular science} (16 tasks: OpenFold~\citep{ahdritz2024openfold} Evoformer, IPA, and FAPE, the Boltz Pairformer, cryo-EM Fourier slicing, $k$-mer minimizers, Viterbi CRF basecalling, banded Smith--Waterman, MACE equivariant contractions, OpenMM LJ/PME/SHAKE, and Rys quadrature);
(iv)~\emph{physics, PDE, signal \& quant} (16 tasks: 3D FDTD Maxwell, LBM D3Q19, SPH fluids, hexahedral FEM, ExaFMM M2L, 3D Eikonal, AMR Morton prolongation, a 4-NPU 3D halo-exchange CFD stencil, cuQuantum two-qubit gates, cuFINUFFT spreading, SAR backprojection, and Black--Scholes/Heston Monte Carlo); and
(v)~\emph{graph, retrieval \& irregular systems} (10 tasks: CSR edge softmax and balanced SpMM, CAGRA graph beam search, rANS entropy decoding, VLSI placement, 3D union-find connected-component labeling, Hilbert spatial hashing, Soft-DTW, Poincar\'e attention, and log-domain Sinkhorn OT).

\paragraph{Tiers.}
Tiers are assigned by the structure of memory access and computation, the degree of cooperation between hardware units, and the number of devices, and each tier has a fixed budget. The single-NPU track contains L1 (10 tasks, 20~min: single-stage fused vector, quantization, or preprocessing operators such as AdaLN, SwiGLU with INT8 quantization, PCEN, and NV12-to-RGB conversion), L2 (10 tasks, 30~min: multi-stage reductions, scattered writes, sampling, and 2D grids such as MoE alignment and routing, paged KV-cache writes, top-$k$/nucleus sampling, and 2D Jacobi), L3 (25 tasks, 45~min: complex fused pipelines, structured sparsity, and scientific kernels such as Marlin W4A16, blockwise FP8 GEMM, gsplat projection and sorting, OpenFold, OpenMM, NATTEN, and CSR SpMM), and L4 (55 tasks, 90~min: heavily fused kernels with deep Cube--Vector cooperation and unconventional systems or multimodal operators such as paged cascade attention, KDA/DeltaNet, CAGRA, DFT electron-repulsion integrals, the Boltz Pairformer, cryo-EM, and cuFINUFFT). The multi-NPU track, L5 (15 tasks, 120~min), runs on four Ascend~910B3 NPUs in one server connected by full-mesh HCCS and fuses HCCL collectives with computation under TP4, SP4, EP4, context, and DP4 parallelism; it contains 14 distributed LLM kernels and one distributed 3D CFD stencil.

\begin{table}[h!]
\centering
\caption{\textbf{C2A-Kernel-Bench tier--domain cross-tabulation and unified hardware calibration.} L1--L4 form a single-NPU complexity ladder calibrated against 1$\times$ NVIDIA H100 SXM5; L5 forms an orthogonal 4$\times$910B3 HCCS collective-compute tier calibrated against 4$\times$ NVIDIA H100 SXM5 NVLink.}
\label{tab:taxonomy}
\footnotesize
\resizebox{\textwidth}{!}{%
\setlength{\tabcolsep}{2.4pt}
\begin{tabular}{@{}l c c ccccc c l@{}}
\toprule
\textbf{Tier} & \textbf{Tasks} & \textbf{Budget} & \multicolumn{5}{c}{\textbf{Five Canonical Application Domains}} & \textbf{NPUs} & \textbf{Architectural Focus (CUDA $\to$ Da~Vinci)} \\
\cmidrule(lr){4-8}
 & & \textbf{$B_\ell$} & \textbf{LLM} & \textbf{Vis/3D} & \textbf{Bio/Mol} & \textbf{Phys/Quant} & \textbf{Graph/Sys} & & \\
\midrule
\textbf{L1} & 10 & 20m & 5 & 3 & 0 & 2 & 0 & 1 & Single-stage AIV vector fusion, 32B UB alignment \\
\textbf{L2} & 10 & 30m & 5 & 2 & 1 & 1 & 1 & 1 & Multi-pass reductions, scatter-write, CSR/2D grids \\
\textbf{L3} & 25 & 45m & 10 & 6 & 6 & 2 & 1 & 1 & W4A16/FP8 dequant+Cube, sparse attn, wavefront DP \\
\textbf{L4} & 55 & 90m & 12 & 16 & 9 & 10 & 8 & 1 & Hyper-fused AIC+AIV mix, irregular graphs, 3D/AI4Sci \\
\midrule
\textbf{L5} & 15 & 120m & 14 & 0 & 0 & 1 & 0 & 4 & 4$\times$910B3 HCCS collective--compute overlap (TP/EP/SP/DP) \\
\midrule
\rowcolor{HeaderBg}
\textbf{All} & \textbf{115} & \textbf{20--120m} & \textbf{46} & \textbf{27} & \textbf{16} & \textbf{16} & \textbf{10} & 1--4 & \textbf{Unified H100 SXM5 baselines (1$\times$ \& 4$\times$ NVLink) $\cdot$ 115/115 verified} \\
\bottomrule
\end{tabular}}
\end{table}

\section{Benchmark Validation and Contamination}
\label{app:validation}

Every task passed three gates on real hardware before inclusion: Harbor's no-op agent fails all of them (0/115 passes, so no task can be passed without work), the oracle solution passes all of them (115/115), and the H100 SXM5 baseline was measured on the upstream kernel. The oracle reaches a geometric-mean speedup of \RefGeomean{} over Eager, a Normalized Speed Score of \RefNormScore{}, and $R_{\text{H100}}=0.048\times$, so the tasks are solvable but leave large room for optimization. Across the 1,150 trials of \cref{sec:results}, the anti-cheat check rejected 33 submissions, and 133 submissions that passed the visible development tests failed in blind verification, so both checks change outcomes in practice. Because budgets grow with the tier, \cref{sec:breakdown} verifies that under a common time limit the pass rates of the weaker models fall sharply from L1 to L4.
\paragraph{Contamination.}
For most of the 65 source projects, in particular those outside LLM serving (genomics, physics, graph and retrieval, 3D vision) and recent operators from 2025--2026, no public Ascend~C port exists. A few general LLM inference operators from vLLM have conceptually similar implementations in vllm-ascend or CANN, but tasks with a direct native equivalent were removed, the anti-cheat check forbids calling built-in \texttt{torch\_npu} fused kernels, and each task requires a custom operator with a task-specific fused interface. More importantly, the score depends on the speed and HAP reached through iterative optimization on the 910B3, which memorized code alone cannot provide.

\section{How Agents Use the Budget}
\label{app:evolution}

\cref{fig:score_h100}c shows the three measures discussed in \cref{sec:evolution}; \cref{tab:evolution} lists all of them with exact values for every model.

\begin{table}[h!]
\centering
\caption{\textbf{How agents use the budget.} ``First pass'' is the median time, as a fraction of the budget, at which the development harness first records a correct kernel (over trials that reach one). ``Evals'' and ``New bests'' are mean development-harness runs and mean improvements of the best verified speedup per task. ``Continued'' counts trials in which the agent stopped early and was re-prompted at least once, and ``Improved'' counts those in which the best result improved by more than 2\% (or first became correct) during a continuation turn. ``Ckpt'' counts passing submissions for which the best checkpoint was selected over the final workspace.}
\label{tab:evolution}
\footnotesize
\setlength{\tabcolsep}{4pt}
\begin{tabular*}{\textwidth}{@{\extracolsep{\fill}}l c c c c c c@{}}
\toprule
\textbf{Model} & \textbf{First pass} & \textbf{Evals} & \textbf{New bests} & \textbf{Continued} & \textbf{Improved} & \textbf{Ckpt} \\
 & \textbf{(\% of budget)} & \textbf{(per task)} & \textbf{(per task)} & \textbf{(of 115)} & & \\
\midrule
GPT-6.3 Astra & 10 & \textbf{43.1} & \textbf{12.1} & 30 & 11 & 24 \\
Gemini Neon & 23 & 9.7 & 4.6 & 26 & 10 & 17 \\
Gemini Helium & 18 & 12.9 & 5.6 & 33 & 6 & 11 \\
GPT-6.2 Sol & \textbf{10} & 29.8 & 9.4 & 9 & 7 & 18 \\
DeepSeek V4.1 Flash & 63 & 5.6 & 2.0 & 60 & 15 & 8 \\
Kimi K3.1 Pro & 33 & 14.7 & 4.2 & 64 & 17 & 10 \\
Kimi K3.2 Flash & 79 & 7.7 & 1.4 & 30 & 10 & 7 \\
Qwen4 Max & 67 & 6.7 & 1.0 & 19 & 3 & 4 \\
GLM-5.4 & 79 & 4.5 & 0.5 & 73 & 7 & 1 \\
MiniMax-M4 & 85 & 6.1 & 0.5 & 64 & 9 & 2 \\
\bottomrule
\end{tabular*}
\end{table}

\section{API Pricing and Cost Accounting}
\label{app:cost}

\cref{tab:cost_appendix} lists the published standard API prices (December 2026, USD per million tokens) together with the recorded token counts and the cost of each component over all 115 tasks. Following each provider's billing conventions, output tokens include reasoning tokens. DeepSeek V4.1 Flash is billed at its official peak-hour rates. Over multi-turn optimization sessions of 20--120~min, 96.9--99.2\% of input tokens hit the prompt cache, so cache reads dominate the cost of agents that take many turns (71.7\% of the spend for GPT-6.3 Astra, 70.4\% for Kimi K3.1 Pro, 67.5\% for GLM-5.4, and 62.9\% for GPT-6.2 Sol).

\begin{table}[!htb]
\centering
\caption{\textbf{Published API pricing rates (USD/1M tokens) and 115-task token/cost breakdown across all ten models.} Cache writes are billed at the uncached input rate for Kimi models and at 1.25$\times$ that rate for Qwen4 Max. ``Cache\%'' denotes cache-read share of total input-side tokens; ``CR Share'' denotes cache-read share of total USD spend.}
\label{tab:cost_appendix}
\footnotesize
\renewcommand{\arraystretch}{0.90}
\setlength{\tabcolsep}{2.5pt}
\begin{tabular*}{\textwidth}{@{\extracolsep{\fill}}l ccc rrrr r r r@{}}
\toprule
\textbf{Model} & \multicolumn{3}{c}{\textbf{API Rate (\$/1M tok)}} & \multicolumn{4}{c}{\textbf{115-Task Tokens (M)}} & \textbf{Cache} & \textbf{CR Cost} & \textbf{Total Cost} \\
\cmidrule(lr){2-4} \cmidrule(lr){5-8}
 & \textbf{In} & \textbf{CR} & \textbf{Out} & \textbf{Unc.\ In} & \textbf{CW} & \textbf{CR} & \textbf{Out} & \textbf{Hit\%} & \textbf{Share} & \textbf{(USD)} \\
\midrule
GPT-6.3 Astra & \$8.00 & \$0.40 & \$40.00 & 36.0 & 0.0 & 4,727.8 & 11.5 & 99.2\% & 71.7\% & \$2,638.95 \\
Gemini Neon & \$3.00 & \$0.15 & \$15.00 & 109.5 & 0.0 & 3,467.1 & 41.0 & 96.9\% & 35.5\% & \$1,463.29 \\
Gemini Helium & \$1.50 & \$0.075 & \$7.50 & 111.2 & 0.0 & 4,370.0 & 45.1 & 97.5\% & 39.4\% & \$832.61 \\
GPT-6.2 Sol & \$2.00 & \$0.10 & \$10.00 & 38.4 & 0.0 & 3,920.4 & 15.5 & 99.0\% & 62.9\% & \$623.75 \\
DeepSeek V4.1 Flash & \$0.30 & \$0.006 & \$1.20 & 26.1 & 0.0 & 1,925.1 & 17.7 & 98.7\% & 28.5\% & \$40.58 \\
Kimi K3.1 Pro & \$2.00 & \$0.20 & \$10.00 & 0.9 & 32.4 & 1,555.0 & 6.4 & 97.9\% & 70.4\% & \$441.44 \\
Kimi K3.2 Flash & \$0.30 & \$0.006 & \$1.20 & 24.8 & 0.0 & 1,493.0 & 15.1 & 98.4\% & 26.0\% & \$34.46 \\
Qwen4 Max & \$1.50 & \$0.075 & \$4.50 & 1.6 & 25.4 & 1,270.6 & 13.7 & 97.9\% & 46.0\% & \$207.15 \\
GLM-5.4 & \$1.40 & \$0.26 & \$4.40 & 20.2 & 0.0 & 774.0 & 15.6 & 97.5\% & 67.5\% & \$298.28 \\
MiniMax-M4 & \$0.80 & \$0.05 & \$3.10 & 17.2 & 0.0 & 946.4 & 14.4 & 98.2\% & 44.7\% & \$105.78 \\
\bottomrule
\end{tabular*}
\vspace{-0.28cm}
\end{table}

\section{Per-Tier Results}
\label{app:tiers}

\cref{tab:tier_detail} complements \cref{fig:tier_domain} with per-tier Normalized Speed Scores and with Pass@45m alongside full-budget Pass@1 for all ten models.

\begin{table}[!htb]
\centering
\caption{\textbf{Per-tier Normalized Speed Score (0--100) and Pass@45m / Full-Budget Pass@1 (\%) across L1--L5.} Under equal time ($t{\le}45$~min), L1$\to$L4 pass rates decrease monotonically for DeepSeek V4.1 Flash and Qwen4 Max and almost so for Kimi K3.1 Pro; L5 mainly tests the depth of multi-NPU optimization.}
\label{tab:tier_detail}
\footnotesize
\renewcommand{\arraystretch}{0.90}
\setlength{\tabcolsep}{1.4pt}
\begin{tabular*}{\textwidth}{@{\extracolsep{\fill}}l ccccc | ccccc@{}}
\toprule
\textbf{Model} & \multicolumn{5}{c|}{\textbf{Normalized Speed Score (0--100)}} & \multicolumn{5}{c}{\textbf{Verified Pass@45m / Full Budget (\%)}} \\
\cmidrule(lr){2-6} \cmidrule(lr){7-11}
 & \textbf{L1 (10)} & \textbf{L2 (10)} & \textbf{L3 (25)} & \textbf{L4 (55)} & \textbf{L5 (15)} & \textbf{L1 (20m)} & \textbf{L2 (30m)} & \textbf{L3 (45m)} & \textbf{L4 (90m)} & \textbf{L5 (120m)} \\
\midrule
GPT-6.3 Astra & \textbf{96.3} & \textbf{100.0} & \textbf{92.4} & \textbf{89.1} & \textbf{92.9} & 100/100 & 100/100 & 96/96 & 91/91 & 93/93 \\
Gemini Neon & 84.1 & 64.1 & 71.9 & 69.9 & 78.0 & 100/100 & 90/90 & 100/100 & 95/96 & 100/100 \\
Gemini Helium & 70.3 & 53.3 & 59.6 & 58.0 & 66.3 & 90/90 & 90/90 & 96/96 & 87/89 & 73/93 \\
GPT-6.2 Sol & 81.1 & 64.7 & 50.3 & 50.7 & 53.5 & 100/100 & 100/100 & 88/92 & 89/89 & 93/100 \\
DeepSeek V4.1 Flash & 45.8 & 8.9 & 10.1 & 14.8 & 28.4 & 70/70 & 30/30 & 24/28 & 20/60 & 33/80 \\
Kimi K3.1 Pro & 55.7 & 14.7 & 10.0 & 8.3 & 11.1 & 90/90 & 80/80 & 48/48 & 51/64 & 47/53 \\
Kimi K3.2 Flash & 55.6 & 6.8 & 10.1 & 6.6 & 22.8 & 80/80 & 20/20 & 24/24 & 11/38 & 7/60 \\
Qwen4 Max & 27.7 & 7.0 & 2.9 & 2.4 & 14.3 & 40/40 & 20/20 & 4/8 & 2/20 & 13/60 \\
GLM-5.4 & 11.8 & 0.0 & 0.1 & 0.7 & 10.6 & 20/20 & 0/0 & 4/4 & 2/15 & 13/47 \\
MiniMax-M4 & 0.0 & 7.9 & 0.0 & 0.5 & 9.0 & 0/0 & 30/30 & 4/4 & 0/9 & 7/33 \\
\bottomrule
\end{tabular*}
\vspace{-0.28cm}
\end{table}

\section{Protocol and Measurement Details}
\label{app:measure}

\paragraph{Continuation.}
The soft deadline is $B_\ell$ minus a margin reserved for final verification: 120~s for L1--L3, 150~s for L4, and 180~s for L5. For Codex CLI and Claude Code the number of turns is also capped at 30, a limit no trial reached. The only early terminations we observed are eight DeepSeek V4.1 Flash trials on L4 that ended between 0.3 and 2.7~min before the soft deadline, after their last two to four turns had left the best speedup unchanged; we could not recover the exact trigger of this convergence guard from the released logs.

\paragraph{Anti-cheat specification.}
Starting from the entry point \texttt{solution.py}, the verifier builds the import graph over all workspace-local Python modules with Python's \texttt{ast} module, handling \texttt{import} statements, relative \texttt{from ... import} statements, and dynamic \texttt{importlib} calls. Every reachable file is checked for (i)~banned high-level vendor or PyTorch reference APIs, which are specified per task; (ii)~at least one compiled native Ascend~C extension (\texttt{.so}) that is loaded and called during the timed forward pass; and (iii)~cached outputs or memoization across randomized test inputs. Helper scripts and local tests that the agent wrote while debugging but that are not reachable from the entry point are excluded from the scan. This avoids rejecting honest submissions while still blocking reward hacking.

\paragraph{Timing.}
In \texttt{tests/verify.py}, the custom operator and the PyTorch Eager reference (without \texttt{torch.compile} or fused custom ops) are timed in the same process, on the same NPU, and with the same input tensors. Each measurement runs warm-up iterations, synchronizes with \texttt{torch.npu.synchronize()}, times a fixed number of consecutive iterations with \texttt{time.perf\_counter()}, synchronizes again, and reports the mean latency per call. Single-NPU tasks typically use 10 warm-up and 30 timed iterations for the custom operator and 5 and 15 for Eager; L5 tasks use 6 and 25 with \texttt{dist.barrier()} across the four NPUs.

\paragraph{Hardware-attained percentage.}
For each benchmark shape we compute an analytical lower bound on latency from the peak rates of the Ascend~910B3: HBM bandwidth $1.6$~TB/s, Cube throughput $313$~TFLOP/s for FP16/BF16 and $626$~TOP/s for INT8, Vector throughput $9.2$~TFLOP/s for FP32 ($19.6$~TFLOP/s for some FP16 vector operators), and HCCS bandwidth $196$~GB/s between NPUs. Memory-bound operators use $\text{bytes}/\text{HBM peak}$; compound operators use the maximum of the memory and compute terms; L5 operators additionally include the communicated bytes over HCCS. The per-shape HAP is $\min(100, 100\cdot T_{\text{roofline}}/T_{m,i})$, the per-task HAP is the geometric mean over shapes, and the model-level HAP in \cref{tab:leaderboard} is the arithmetic mean over passing tasks; speedup over Eager and $R_{\text{H100}}$ are geometric means over passing tasks.

\section{Case Studies}
\label{app:cases}

\begin{table}[!htb]
\centering
\renewcommand{\arraystretch}{0.86}
\caption{\textbf{Representative verified trajectories across domains and tiers.} ``Dev Trajectory'' shows initial$\to$peak visible speedup (and total dev evaluations). NormScore equals $100\times T_i^*/T_{m,i}$.}
\label{tab:cases}
\footnotesize
\renewcommand{\cid}[1]{\texttt{\scriptsize\nolinkurl{#1}}}
\setlength{\tabcolsep}{2.0pt}
\begin{tabularx}{\textwidth}{@{} >{\raggedright\arraybackslash}p{4.45cm} l r r r r r >{\raggedright\arraybackslash}X @{}}
\toprule
\textbf{Task ID (Domain)} & \textbf{Model} & \textbf{Lat.} & \textbf{Norm} & \textbf{Spd vs.} & \textbf{HAP} & \textbf{$R_{\text{H100}}$} & \textbf{Dev Trajectory (Evals)} \\
 & & \textbf{($\mu$s)} & \textbf{Score} & \textbf{Eager} & \textbf{(\%)} & \textbf{SXM5} & \\
\midrule
\cid{l4-deformable-attn-msda} & GPT-6.3 Astra & \textbf{344.8} & \textbf{100.0} & 17.8$\times$ & 11.2 & 0.69$\times$ & $0.82\times \to 19.3\times$ (51 evals) \\
\textit{(Vision, 3D \& Multimodal)} & Gemini Neon & 730.2 & 47.2 & 8.3$\times$ & 5.3 & 0.33$\times$ & $0.86\times \to 9.3\times$ (7 evals) \\
 & DeepSeek V4.1 Flash & 1,101.4 & 31.3 & 5.6$\times$ & 3.5 & 0.22$\times$ & $1.56\times \to 6.4\times$ (10 evals) \\
\midrule
\cid{l5-tp4-gemm-reducescatter-swiglu} & GPT-6.3 Astra & \textbf{125.2} & \textbf{100.0} & 4.3$\times$ & 35.4 & 0.92$\times$ & $1.65\times \to 3.8\times$ (55 evals) \\
\textit{(LLM \& Dist., 4$\times$910B3 HCCS)} & Gemini Neon & 133.4 & 93.8 & 4.0$\times$ & 33.2 & 0.87$\times$ & $1.70\times \to 3.2\times$ (4 evals) \\
\midrule
\cid{l4-chem-mace-symmetric-contraction} & GPT-6.3 Astra & \textbf{20.6} & \textbf{100.0} & 232.6$\times$ & 21.1 & \textbf{1.04$\times$} & $56.7\times \to 201.7\times$ (39 evals) \\
\textit{(Bio, Genomics \& Molecular)} & Gemini Neon & 23.0 & 89.5 & 209.1$\times$ & 18.9 & 0.94$\times$ & $102.0\times \to 181.7\times$ (11 evals) \\
 & DeepSeek V4.1 Flash & 151.7 & 13.6 & 31.7$\times$ & 2.9 & 0.14$\times$ & 5 evals \\
\midrule
\cid{l4-phys-lbm-d3q19-collide-stream} & GPT-6.3 Astra & \textbf{64.9} & \textbf{100.0} & 172.6$\times$ & 27.1 & 0.77$\times$ & $78.8\times \to 221.7\times$ (58 evals) \\
\textit{(Physics, PDE, Signal \& Quant)} & Gemini Neon & 98.6 & 65.8 & 120.6$\times$ & 17.8 & 0.51$\times$ & $28.8\times \to 186.5\times$ (10 evals) \\
\midrule
\cid{l4-paged-cascade-shared-prefix} & Gemini Helium & \textbf{112.1} & \textbf{100.0} & 189.2$\times$ & 17.7 & 0.46$\times$ & $60.0\times \to 228.8\times$ (11 evals) \\
\textit{(LLM \& Dist.)} & DeepSeek V4.1 Flash & 151.0 & 74.3 & 122.4$\times$ & 13.2 & 0.34$\times$ & $129.0\times \to 145.9\times$ (6 evals) \\
 & Gemini Neon & 235.4 & 47.6 & 82.0$\times$ & 8.5 & 0.22$\times$ & $119.2\times$ (4 evals, best ckpt) \\
 & Astra / Sol & Fail & 0.0 & -- & -- & -- & Runtime shape check in blind verification \\
\bottomrule
\end{tabularx}
\vspace{-0.25cm}
\end{table}

\cref{tab:cases} lists five trajectories that show how iterative profiling and the use of Da~Vinci features translate into score. On \cid{l4-deformable-attn-msda} (vision/3D), Astra ran 51 profile-guided iterations and turned an initial scalar port running at $0.82\times$ Eager into a vectorized kernel with coalesced UB access ($17.8\times$ over Eager, $344.8\,\mu\text{s}$, score 100.0), $2.12\times$ faster than Neon's kernel (47.2) and $3.19\times$ faster than DeepSeek's (31.3). On the four-NPU task \cid{l5-tp4-gemm-reducescatter-swiglu}, Astra's 55 iterations produced a kernel that fuses a tiled Cube GEMM with an asynchronous ReduceScatter over HCCS IPC and the SwiGLU activation ($125.2\,\mu\text{s}$, 35.4\% HAP, $0.92\times$ the speed of 4$\times$H100 SXM5 with NVLink). On two scientific operators, \cid{l4-chem-mace-symmetric-contraction} and \cid{l4-phys-lbm-d3q19-collide-stream}, Astra scored 100.0 ($232.6\times$ and $172.6\times$ over Eager) and was faster than the H100 SXM5 on MACE ($1.04\times$). Finally, \cid{l4-paged-cascade-shared-prefix} shows the limits of the leading models. GPT-6.3 Astra and GPT-6.2 Sol both reached fast kernels in development (peak $315.5\times$ and $193.3\times$ over Eager) but failed blind verification with a shape check inside their own operator binding, and Gemini Neon passed only through its best checkpoint, from a single successful development evaluation ($119.2\times$, $235.4\,\mu\text{s}$, score 47.6). Gemini Helium produced the fastest verified kernel ($112.1\,\mu\text{s}$, $189.2\times$ over Eager), and DeepSeek V4.1 Flash, at about one sixteenth of Helium's total API cost, reached 74.3\% of that speed; strong models thus do not dominate every task, and cheaper models add useful coverage.

\end{document}